\documentclass[11pt]{article}

\usepackage[letterpaper,margin=1in]{geometry}
\usepackage[T1]{fontenc}
\usepackage[utf8]{inputenc}
\usepackage{lmodern}
\usepackage{microtype}

\usepackage[dvipsnames]{xcolor}
\usepackage{graphicx}
\usepackage{amsmath,amssymb}
\usepackage{xspace}
\usepackage[numbers,sort&compress]{natbib}
\usepackage[format=plain,labelformat=simple,labelsep=period,font=small]{caption}
\usepackage[font=footnotesize,skip=3pt,subrefformat=parens]{subcaption}
\usepackage[hyphens]{url}
\usepackage{authblk}

\makeatletter
\DeclareRobustCommand\onedot{\futurelet\@let@token\@onedot}
\def\@onedot{\ifx\@let@token.\else.\null\fi\xspace}
\def\eg{\emph{e.g}\onedot} 
\def\ie{\emph{i.e}\onedot}

\makeatother

\newcommand{\TODO}[1]{\textbf{\color{red}[TODO: #1]}}

\renewcommand{\TODO}[1]{}

\usepackage{booktabs}
\usepackage{multirow}
\usepackage{comment}
\usepackage{colortbl} 

\definecolor{celesteDark}{HTML}{1C6E9C}   
\definecolor{celesteMid}{HTML}{CFE9F6}    
\definecolor{celesteLight}{HTML}{EEF7FC}  
\definecolor{refGray}{HTML}{8A8A8A}       
\definecolor{refBg}{HTML}{F5F5F5}         

\newcommand{\ms}[2]{#1{\scriptsize\,\textcolor{refGray}{$\pm$#2}}}
\newcommand{\best}[2]{\cellcolor{celesteMid}\textbf{#1}{\scriptsize\,\textcolor{refGray}{$\pm$#2}}}
\newcommand{\second}[2]{\underline{#1}{\scriptsize\,\textcolor{refGray}{$\pm$#2}}}
\newcommand{\refv}[2]{\textcolor{refGray}{#1{\scriptsize\,$\pm$#2}}}
\newcommand{\pair}[2]{#1\textcolor{refGray}{\,/\,}#2}
\newcommand{\bestpair}[2]{\cellcolor{celesteMid}\textbf{#1}\textcolor{refGray}{\,/\,}\textbf{#2}}
\newcommand{\hd}[1]{\textcolor{celesteDark}{\textbf{#1}}}

\definecolor{linkblue}{rgb}{0.21,0.49,0.74}
\usepackage[breaklinks,colorlinks,allcolors=linkblue]{hyperref}

\title{CELESTE: Grounding Concept-Based Explanations\\in What the Classifier Sees}

\author[1]{Eleonora Poeta}
\author[1]{Lorenzo Vaiani}
\author[1]{Eliana Pastor}
\author[1]{Tania Cerquitelli}
\author[1]{Luca Cagliero}
\author[1]{Elena Baralis}
\affil[1]{Politecnico di Torino}
\affil[ ]{\texttt{\small \{name.surname@polito.it\}}}
\date{}

\begin{document}
\maketitle

\begin{abstract}
Concept-based models explain image classifiers in human-understandable terms,
but most of them reduce each concept to a scalar score computed from the whole image,
so the classifier never sees the visual evidence behind it. To address this, we introduce
CELESTE, a concept-based classifier in which each concept is discovered, named,
localized at the pixel level, and passed to the classifier as a visual token,
with no concept annotations, predefined vocabulary, or fine-tuning of foundation
models. A frozen vision-language model names the concepts in an image, a
text-promptable segmenter grounds them, and each is encoded as a
\emph{spotlight} token that keeps its local context. A lightweight Transformer
classifies from these tokens, so each prediction is traced to named image
regions. On five scene, food, and multi-label benchmarks, CELESTE outperforms a
concept bottleneck model built on the same concepts and approaches a black-box CLIP
classifier. In a user study, participants recovered the model's prediction from
its concepts alone in 80\% of cases (chance 25\%) and agreed with its attention
ranking in 83\% of comparisons (chance 50\%).
\end{abstract}

    

\section{Introduction}\label{sec:intro}
Deep image classifiers achieve remarkable accuracy, but their decisions still remain opaque. Post-hoc saliency methods~\cite{selvaraju2017grad,sundararajan2017axiomatic} highlight \emph{where} a model looks, but not \emph{what} it sees~\cite{rudin2019stop}. Concept-based models~\cite{poeta2026concept} address this by expressing predictions in terms of human-interpretable concepts.
Concept bottleneck models (CBMs)~\cite{koh2020concept, kim2023probabilistic} incorporate them directly into the prediction process by introducing an intermediate concept representation that the classifier uses to make predictions, thereby providing interpretability by design.
However, traditional CBMs require dense concept annotations, which can be costly to obtain. More recent generative approaches~\cite{oikarinen2023labelfree,yang2023language} remove this requirement by automatically generating concept vocabularies, typically using language models, and estimating their presence in images.
However, these vocabularies are typically defined at the class level. 
As a result, the concepts may not correspond to the visual content of individual images and are not explicitly grounded in the regions they describe.
More importantly, in both cases a concept enters the model as a score or a
binary label: the model never \emph{sees} the concept, and the explanation loses its visual meaning.
Object-centric CBM approaches~\cite{steinmann2025object} take a step towards visual grounding by detecting concepts as objects building the concept bottleneck from their visual representations. Yet, the concepts they can express are limited by the object detector's label set. 
Moreover, the full image is typically provided alongside the object representations~\cite{steinmann2025object}, allowing the classifier to rely on it, potentially bypassing the concept-based representation.

In this work, we investigate how to let a concept-based model \emph{see} its concepts. We automatically discover concepts from images, name them in natural language, and ground them at the pixel level, so that each concept is represented by its visual evidence and the classifier predicts directly from localized image regions. Integrating such visually grounded concepts into a concept-based classifier, however, poses three challenges:

\begin{figure}[t]
    \centering
    \includegraphics[width=0.8\linewidth]{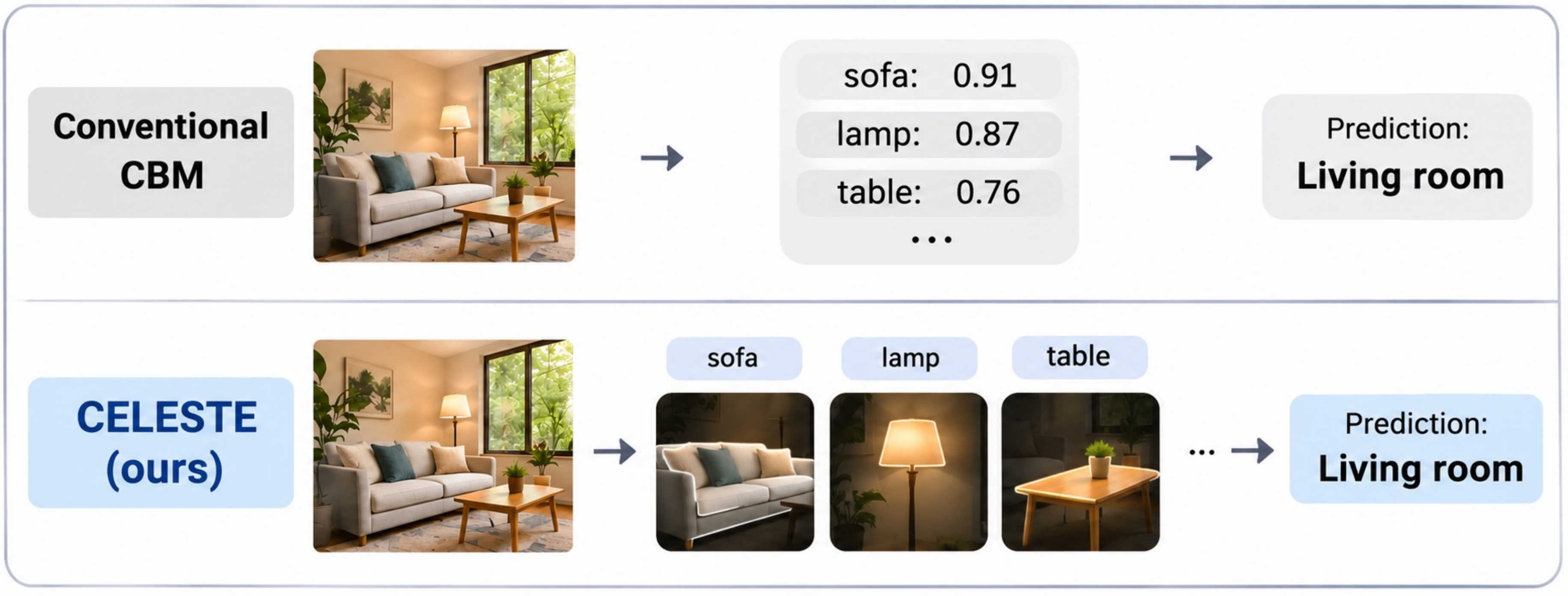}
    \caption{Top: Conventional CBMs~\cite{koh2020concept} give each concept a single score that shows neither where the concept is nor what supports it. Bottom: CELESTE grounds each concept in the image as a spotlight token (a localized crop with the context dimmed) and predicts from these tokens, so the visual evidence behind each concept can be inspected.}
    \label{fig:teaser}
\end{figure}

\textbf{i) Concept discovery and grounding.} Vision-Language Models (VLMs) can list the concepts in an image but cannot tell where they are as they do not provide pixel-level localization. Conversely, text-promptable segmenters can localize image regions but cannot identify what those regions encode. End-to-end segment-and-caption models~\cite{yuan2026sa2va} address both tasks jointly, but must share their capacity between concept identification and localization tasks.
 
\textbf{ii) Concept encoding.} Once a concept is localized, we need to represent its visual content while preserving the information necessary to recognize it.
Masking all pixels outside the concept in the original image produces inputs dominated by black pixels, far from the distribution the encoder was trained on. 
Cropping the masked region mitigates this problem but still removes the surrounding context that makes a concept recognizable. Conversely, a bounding-box crop preserves this context but does not explicitly distinguish the concept from other visual elements within the crop.
 
\textbf{iii) Context without leakage.} Individual concept regions do not capture the
global layout and texture of an image, on which tasks such as scene recognition rely. Adding the full image, as in~\cite{steinmann2025object}, restores context but also exposes all concepts simultaneously, allowing the classifier to rely on the full-image representation and potentially bypass individual concept tokens.

In this work, we introduce CELESTE (Fig.~\ref{fig:teaser}), a concept-based model that addresses these challenges without concept annotation, a predefined concept space, or fine-tuning any foundation model.
To address i), we follow a \emph{discover-then-ground} paradigm that separates concept identification from localization, letting each model perform the task it specializes in. A VLM acts as an open-vocabulary annotator, identifying and naming the concepts \textit{visible} in each image; then a text-promptable segmenter localizes each concept as a pixel-level mask.
Using segmentation rather than object detection also yields finer-grained
concepts, \eg, materials, parts and stuff-like regions. 

To handle ii), we introduce the \emph{Spotlight} token, inspired by visual prompting~\cite{shtedritski2023does,yang2023fine}. For each concept, we extract the bounding-box crop of its segmented region, preserving the original pixels within the mask and dimming those outside it. 
This representation highlights the concept while preserving its local context. 
We use a frozen CLIP encoder~\cite{radford2021learning} to transform each crop into a visual concept token. 
A lightweight Transformer then uses these tokens to predict the image class, while its attention can rank the individual concepts, each linked to a named, localized region.
Finally, for iii), CELESTE classifies from concept tokens only, preventing the classifier from bypassing the concept-based representation through access to the full image. 
 
In summary, our contributions are:
\begin{itemize}
\item We present CELESTE, a concept-based image classifier that automatically discovers and grounds concepts at the pixel level, without concept annotations, predefined vocabularies, or fine-tuning of foundation models. We introduce the \emph{spotlight} token, which encodes each concept through its visual content while preserving its local context.
\item We study the role of visual context in concept-based classification. We show that concept regions alone can limit performance, and that adding a background token recovers most of the gap without the information leakage of full-image inputs.
\item On five benchmarks spanning scene, food, and multi-label recognition, CELESTE outperforms a concept bottleneck model built from the same concepts, while providing visually grounded explanations.
\item We assess the faithfulness of CELESTE's explanations through attention analysis and leave-one-concept-out ablations, and their plausibility and perceived reliability through a user study.
\end{itemize}

\begin{figure*}[t]
    \centering
    \includegraphics[width=\textwidth]{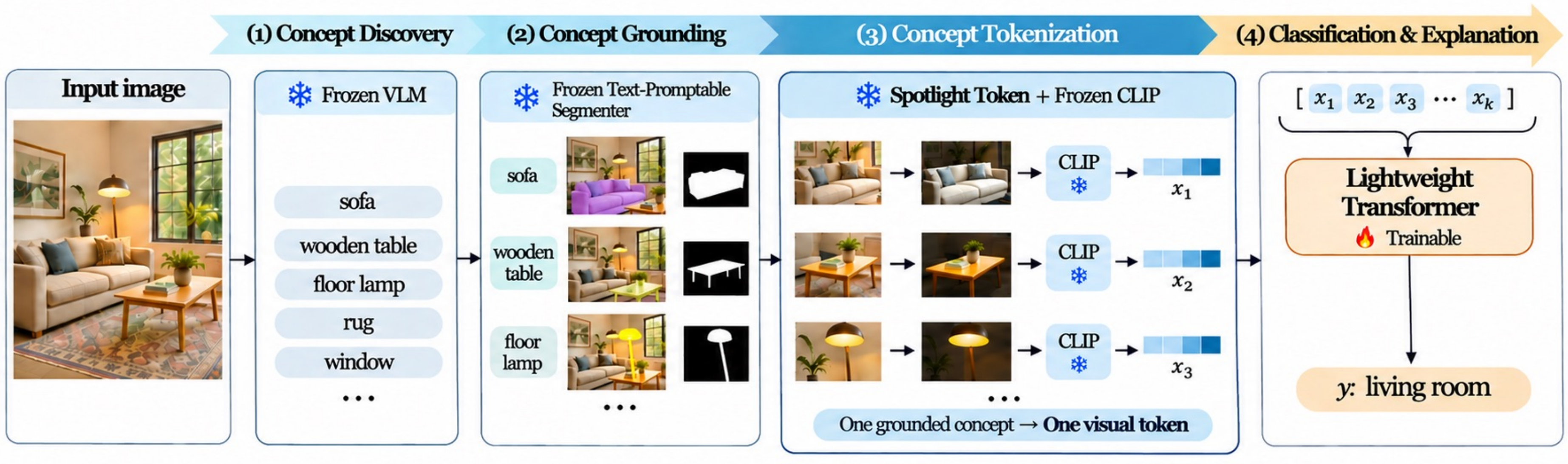}
    \caption{\textbf{Overview of CELESTE.}
    Given an image, a frozen VLM lists the concepts that
    are clearly visible in it, and a frozen text-promptable
    segmenter grounds each concept.
    Each grounded concept is rendered as a spotlight view
    and encoded into a visual token using a frozen CLIP
    image encoder.
    A lightweight Transformer performs classification
    from the resulting concept tokens.}
    \label{fig:overview}
\end{figure*}

\section{Related works}
\noindent\textbf{Concept-based models.} Traditional CBMs~\cite{poeta2026concept,koh2020concept,kim2023probabilistic} predict human-defined concepts and then the class from them, requiring concept annotations. 
Label-free and language-guided CBMs~\cite{oikarinen2023labelfree,yang2023language} generate the vocabulary
with a language model and score it with CLIP~\cite{radford2021learning},
while other works decompose the CLIP embedding into named sparse
components~\cite{bhalla2024interpreting,rao2024discover}. Grounded variants
use detectors or segmenters to supervise~\cite{srivastava2024vlg} or
propose~\cite{prasse2025data} concepts. In all cases, however, the classifier receives scalar concept scores computed from the entire image, not the visual evidence for each concept. CELESTE has no bottleneck nor predefined concept space: each concept is a named image region that enters the classifier as a visual token.

\noindent\textbf{Object-centric concepts.} 
Closest to our approach, OCB~\cite{steinmann2025object}, which identifies object regions using class-agnostic proposals from Mask R-CNN~\cite{ross205fast,he2017mask} or SAM~\cite{kirillov2023segment}, extracts their bounding-box crops, and encodes them together with the full image into SpLiCE~\cite{bhalla2024interpreting} concept scores.
CELESTE differs in three main aspects. First, a VLM identifies and names concepts before text-promptable segmentation localizes them, allowing finer-grained concepts such as materials, textures, and object parts. Second, each concept is represented by a single visual token rather than concept scores. Finally, CELESTE does not provide the full image to the classifier, but optionally incorporates a background token that excludes the identified concept regions.

\noindent\textbf{Open-vocabulary grounding.} SAM~\cite{kirillov2023segment}
segments from spatial prompts and SAM3~\cite{carion2026sam} from short noun
phrases. Grounded SAM~\cite{ren2024grounded} combines an open-set
detector~\cite{liu2024grounding} with SAM, while multimodal LLMs such as
LISA~\cite{lai2024lisa}, GLaMM~\cite{rasheed2024glamm} and
Sa2VA~\cite{yuan2026sa2va} jointly describe and segment image regions, sharing their
capacity between the two tasks. Like Grounded SAM, we instead combine
specialized models: a VLM~\cite{bai2025qwen3vltechnicalreport} identifies and names concepts, while a segmenter grounds them in the text.
\section{Method}
\noindent\textbf{Problem setting.} Given an image $I \in \mathbb{R}^{H\times W\times 3}$, we aim to predict its label $y$, either a single class among $N$ or, for multi-label tasks, a binary vector $y \in \{0,1\}^{N}$, and to explain the prediction in terms of \textit{named regions} of $I$. 
To this end, we represent $I$ as a set of concepts $\mathcal{C}(I)=\{c_k\}_{k=1}^{K}$, where each concept $c_k$ is a word $w_k$ paired with a binary mask $M_k \in \{0,1\}^{H\times W}$ localizing it in the image. 
Each concept is encoded into a single token $x_k \in \mathbb{R}^{D}$ computed from the image only, and the
classifier predicts $y$ from the set $X=\{x_k\}_{k=1}^{K}$. The word $w_k$ is never given to the classifier: it is only used to guide segmentation and to name the corresponding region in the explanation. 
The number of concepts $K$ varies across images.

\noindent\textbf{Overview.} Fig.~\ref{fig:overview} gives an overview of CELESTE. 
First, a VLM proposes the concept words $\{w_k\}$
(Sec.~\ref{sec:discovery}). 
Then, a text-promptable segmenter grounds each word as a mask $M_k$ (Sec.~\ref{sec:grounding}). 
In Sec.~\ref{sec:tokens}, we detail how each grounded concept is turned into a \emph{spotlight} token by a frozen CLIP encoder, and how context can optionally be restored with a background token. 
Lastly, in Sec.~\ref{sec:classifier}, we describe the lightweight Transformer that classifies the token set and whose attention provides the explanation. All foundation models are kept frozen, and only the classifier is trained.

\subsection{Concept discovery}\label{sec:discovery}
We use a VLM as an open-vocabulary concept annotator. 
Given an image $I$ and a prompt $p$, the VLM generates a list of concept words:
\begin{equation}
\{w_k\}_{k=1}^{K'} = \mathrm{VLM}(I, p).
\end{equation}
The prompt asks for concepts that are \emph{clearly visible} in the image, including objects, textures, colors, and attributes, expressed as lowercase single words or two-word compounds. It explicitly forbids guessing, describing the scene's purpose, or generating longer phrases or explanations.
We use greedy decoding with a maximum of 64 new tokens. Prompts are detailed in the supplementary material. 
We parse the generated output, convert it to lowercase, remove duplicates, and apply a stop-word filter. To prevent the VLM from simply naming the class, we remove every concept that shares a (plural-stemmed) word with \emph{any} class name of the dataset (\eg, ``airport'', due to \emph{airport\_inside}). 
The filter does not depend on the image label, so it is applied identically at training and test time and to all baselines.

\subsection{Concept grounding}\label{sec:grounding}
Each concept word $w_k$ is used as a text prompt for a text-promptable segmentation model, which localizes the corresponding regions in the original image and returns a set of instance masks
$\{M_k^{j}\}_j$. We keep those with scores above $0.5$ and binarize them at the same threshold. 
A concept may correspond to several instances, one, or none. 
We merge all instances of the same concept into a single union mask:
\begin{equation}
M_k = \textstyle\bigcup_j M_k^{j},
\end{equation}
This ensures that each concept is associated with a single region, which will subsequently be encoded as a single visual token, avoiding redundant representations when multiple instances are detected (\eg, several `lights'). 
Concepts that the segmenter cannot ground are discarded, ensuring that every token is associated with visual evidence. By identifying concepts before localizing them, we explicitly associate each concept with its visual evidence while allowing each model to perform the task it specializes in.

\subsection{Concept tokens}\label{sec:tokens}
\noindent\textbf{Encoding a concept.} 
We encode the segmented concept as tokens using a vision encoder $E$. As discussed in Sec.~\ref{sec:intro}, blacking out everything outside a concept pushes the input away from what the vision encoder was trained on, while a plain bounding-box crop does not tell the encoder which pixels belong to the concept.
Following visual prompting~\cite{shtedritski2023does,yang2023fine}, we define the \emph{spotlight} token of concept $c_k$ as:
\begin{equation}
V_k = \mathrm{crop}_{\,b(M_k)}\big(M_k \odot I + \delta\,(1-M_k)\odot I\big),
\end{equation}
where $b(M_k)$ is the bounding box of $M_k$ enlarged by a relative margin $m$, and $\delta \in [0,1]$ dims the pixels that do not belong to the concept. 
We use $\delta = 0.4$ and $m = 0.1$. 
The spotlight view preserves the original pixels within the concept region while dimming the surrounding pixels, highlighting the concept without removing its local context.

We extract \textit{spotlight} token projected image-text embedding and apply $\ell_2$-normalization:
\begin{equation}
x_k = \frac{E(V_k)}{\lVert E(V_k)\rVert_2}.
\end{equation}

\subsection{Classifier and explanation}\label{sec:classifier}
\noindent\textbf{Classifier.}
A lightweight Transformer predicts the class label from the concept tokens.
Each token $x_k \in \mathbb{R}^{D}$ ($D{=}768$) is linearly projected to $d{=}512$, layer-normalized, and summed with a learned token-type embedding that distinguishes concept tokens from context tokens (background or full image, Sec.~\ref{par:celeste_variants}).
We prepend a learned query token $q$, acting as a \texttt{[CLS]} token, and process the sequence with a single Transformer encoder layer $T$:
\begin{equation}
[\,z_q, z_1, \dots, z_K\,] = T\big([\,q, \tilde{x}_1, \dots, \tilde{x}_K\,]\big),
\qquad
\hat{y} = W z_q,
\end{equation}
where $\tilde{x}_k$ is the projected token and $W$ a linear head.
Concepts form an unordered set of variable size, so we use no positional encoding and mask padded positions.
All non-linearity, including interactions between concepts, lies in $T$ (pre-norm, 8 heads, ReLU feed-forward of size $2d$, dropout $0.1$; about 2M parameters).
 
\noindent\textbf{Training.} 
We train only the projection layer, token-type embeddings, query token, Transformer layer, and classification head, keeping the foundation models frozen.
For single-label tasks, we minimize cross-entropy with label smoothing of $0.1$; for multi-label tasks, we use binary cross-entropy with per-class positive weights to compensate for label imbalance. Optimization details are reported in the supplementary material.

\noindent\textbf{Explanation.}
We explain each prediction with the attention that the query token pays to each concept token, averaged over the $H$ heads:
\begin{equation}
a_k = \frac{1}{H}\sum_{h=1}^{H} A_h[q, k],
\end{equation}
where $A_h \in \mathbb{R}^{(K+1)\times(K+1)}$ is the attention matrix of head $h$.
Since each concept is exactly one token linked to its mask, the explanation is a ranked list of named, localized image regions.
Attention is not always a faithful explanation~\cite{jain2019attention,wiegreffe2019attention}; our single-layer design, where concept tokens are encoded independently and not contextualized before the query attends to them, is the favorable case,
and we verify faithfulness in Sec.~\ref{sec:expl}.
\section{Experiments}

\begin{table*}[t]
\centering
\caption{\textbf{Main results.} Test results (mean $\pm$ std over three seeds,
official test splits) of a concept bottleneck model (CBM) and of two
CELESTE\ variants: \emph{Spotlight} (spotlight token) and \emph{Spotlight + Bg}
(spotlight token plus the background token). Single-label: balanced accuracy,
macro-F1, accuracy. Multi-label: mAP on PASCAL VOC and per-rule balanced
accuracy on COCOLogic-V2~\cite{steinmann2026cocologic}, macro-F1 and exact
match at threshold 0.5. The black-box CLIP model (\textcolor{refGray}{grey})
is reported separately as a non-interpretable reference and is not ranked.
Among interpretable models, best per row in bold and highlighted, second best
underlined.}
\label{tab:main}
\small
\setlength{\tabcolsep}{6pt}
\renewcommand{\arraystretch}{1.12}
\begin{tabular}{ll >{\columncolor{refBg}}c c >{\columncolor{celesteLight}}c >{\columncolor{celesteLight}}c}
\toprule
& & \cellcolor{white} & & \multicolumn{2}{c}{\cellcolor{white}\hd{CELESTE}} \\
\cmidrule(lr){5-6}
\textbf{Dataset} & \textbf{Metric} &
\textbf{Black-box CLIP} & \textbf{CBM} &
\hd{Spotlight} & \hd{Spotlight + Bg} \\
\midrule
\multirow{3}{*}{MIT Indoor 67}
    & Bal. Acc. & \refv{93.39}{0.11} & \ms{87.21}{0.32} & \second{91.35}{0.19} & \best{92.45}{0.08} \\
    & Macro-F1  & \refv{93.41}{0.12} & \ms{87.09}{0.33} & \second{91.35}{0.21} & \best{92.44}{0.05} \\
    & Accuracy  & \refv{93.43}{0.10} & \ms{87.15}{0.32} & \second{91.39}{0.20} & \best{92.51}{0.07} \\
\midrule
\multirow{3}{*}{SUN397}
    & Bal. Acc. & \refv{81.13}{0.02} & \ms{64.23}{0.05} & \second{76.38}{0.05} & \best{77.62}{0.13} \\
    & Macro-F1  & \refv{80.84}{0.03} & \ms{63.27}{0.04} & \second{76.07}{0.03} & \best{77.30}{0.16} \\
    & Accuracy  & \refv{81.03}{0.02} & \ms{63.92}{0.04} & \second{76.31}{0.05} & \best{77.55}{0.13} \\
\midrule
\multirow{3}{*}{Food-101}
    & Bal. Acc. & \refv{95.75}{0.02} & \ms{83.83}{0.19} & \second{93.64}{0.17} & \best{94.11}{0.08} \\
    & Macro-F1  & \refv{95.75}{0.02} & \ms{83.77}{0.19} & \second{93.64}{0.17} & \best{94.10}{0.09} \\
    & Accuracy  & \refv{95.75}{0.02} & \ms{83.83}{0.19} & \second{93.64}{0.17} & \best{94.11}{0.08} \\
\midrule
\multirow{3}{*}{PASCAL VOC}
    & mAP         & \refv{91.70}{0.02} & \ms{81.86}{0.25} & \second{90.77}{0.09} & \best{91.54}{0.16} \\
    & Macro-F1    & \refv{83.80}{0.13} & \ms{63.92}{0.12} & \second{81.73}{1.75} & \best{81.91}{2.36} \\
    & Exact Match & \refv{64.58}{0.51} & \ms{30.17}{0.46} & \best{60.45}{3.36} & \second{57.89}{5.65} \\
\midrule
\multirow{3}{*}{COCOLogic-V2}
    & B-Acc.      & \refv{87.12}{0.03} & \ms{84.78}{0.04} & \second{86.85}{0.12} & \best{88.03}{0.11} \\
    & Macro-F1    & \refv{43.11}{0.03} & \ms{40.43}{0.13} & \second{42.26}{0.28} & \best{42.81}{0.44} \\
    & Exact Match & \refv{18.62}{0.22} & \ms{14.51}{0.18} & \best{19.20}{1.03} & \second{18.66}{0.45} \\
\bottomrule
\end{tabular}
\end{table*}
\begin{table}[t]
\centering
\caption{\textbf{Comparison with OCB.} CELESTE\ with the full-image token
(mean $\pm$ std over three seeds), \ie, with the same input as
OCB~\cite{steinmann2025object}: the concepts and the full image. OCB values
are taken from the original papers, and CELESTE\ is evaluated with the same
metric: mAP on PASCAL VOC, accuracy on SUN397~\cite{steinmann2025object}, and
per-rule balanced accuracy on COCOLogic-V2~\cite{steinmann2026cocologic}. For
OCB we report the best variant: RCNN proposals on VOC and SUN397, MLP head on
COCOLogic-V2. Best per row in bold.}
\label{tab:fullimage}
\small
\setlength{\tabcolsep}{4pt}
\renewcommand{\arraystretch}{1.12}
\begin{tabular}{ll >{\columncolor{celesteLight}}c c}
\toprule
\textbf{Dataset} & \textbf{Metric} & \hd{CELESTE + Full img.} & \textbf{OCB} \\
\midrule
PASCAL VOC   & mAP    & \best{92.05}{0.06} & \ms{85.75}{0.01} \\
SUN397       & Acc.   & \best{80.15}{0.19} & \ms{75.28}{0.04} \\
COCOLogic-V2 & B-Acc. & \best{87.46}{0.21} & \ms{86.20}{0.30} \\
\bottomrule
\end{tabular}
\end{table}
\begin{table}[t]
\centering\small
\caption{\textbf{Token design.} One token per concept in three variants.
Balanced accuracy / macro-F1 (\%) for MIT, SUN397, Food-101; mAP / macro-F1
for VOC; per-rule balanced accuracy / macro-F1 for COCOLogic-V2. Mean over
3 seeds. The design adopted in CELESTE\ (\emph{Spotlight}) is shaded. Best per
row in bold.}
\label{tab:token_qwen}
\setlength{\tabcolsep}{3.5pt}
\renewcommand{\arraystretch}{1.12}
\begin{tabular}{l c c >{\columncolor{celesteLight}}c}
\toprule
 & \textbf{Mask only} & \textbf{Spotlight$+$contour} & \hd{Spotlight}\\
\midrule
MIT      & \pair{75.2}{75.1} & \pair{90.2}{90.2} & \bestpair{91.4}{91.4}\\
SUN397   & \pair{58.1}{57.7} & \pair{75.1}{74.8} & \bestpair{76.4}{76.1}\\
Food-101 & \pair{75.5}{75.4} & \pair{93.1}{93.1} & \bestpair{93.6}{93.6}\\
\midrule
VOC            & \pair{79.3}{64.9} & \pair{90.2}{79.2} & \bestpair{90.8}{81.7}\\
COCOLogic-V2 & \pair{84.7}{37.4} & \pair{86.5}{40.6} & \bestpair{86.9}{42.3}\\
\bottomrule
\end{tabular}
\end{table}

\subsection{Experimental setup}\label{sec:setup}
\noindent\textbf{Datasets.} We evaluate CELESTE on five benchmarks covering three tasks. \emph{Scene recognition}: MIT Indoor 67~\cite{quattoni2009recognizing} 
and SUN397~\cite{xiao2010sun}, 
\emph{Food recognition}: Food-101~\cite{bossard2014food} 
\emph{Multi-label recognition requiring reasoning over multiple
objects}: PASCAL VOC 2012~\cite{everingham2015pascal} 
and COCOLogic-V2~\cite{steinmann2026cocologic}, which defines 10 classes through logical rules over MSCOCO objects, including object counting, as a multi-label task with hard negatives near the rule boundaries.


\noindent\textbf{CELESTE variants.}\label{par:celeste_variants} We evaluate three versions of CELESTE.
\emph{Spotlight} classifies based solely on the concept tokens, so every
input to the classifier is a grounded, named concept.
\emph{Spotlight\,+\,Bg} adds a single \emph{background token}: the
CLIP embedding of the image with all grounded concept regions blacked out,
$I_{\mathrm{bg}} = \big(1-\bigcup_k M_k\big)\odot I$. This token captures
the visual context that the discovered concepts do not cover, and its
attention weight measures how much the prediction depends on it. Both
variants are compared with the CBM, which uses the same concepts, and with
the black-box CLIP reference. Finally, \emph{CELESTE,+\,Full Image} adds the CLIP embedding of the entire,
unmasked image as an extra token alongside the concept tokens. This variant
tests whether grounded concepts still help when the classifier also has
access to all the information the black-box model sees. Because the full
image overlaps with every concept region, it can absorb evidence that the
concepts would otherwise carry, so this variant trades some interpretability
for accuracy.

\noindent\textbf{Evaluation metrics.} For single-label tasks, we report balanced accuracy, macro-F1 and accuracy. For multi-label tasks, we report the standard metric of each benchmark, \ie, mAP on PASCAL VOC and per-rule balanced accuracy on COCOLogic-V2~\cite{steinmann2026cocologic}, together with
macro-F1 and exact match at threshold $0.5$.

\noindent\textbf{Baselines.} To assess the validity of our approach, we
compare against the following models, all built on the same frozen CLIP
encoder:
\begin{itemize}
\item \emph{Black-box CLIP}: a two-layer MLP (Linear--ReLU--Dropout--Linear, about 0.6M parameters) on the full-image CLIP embedding. It sees the whole image without any interpretable structure and serves as a non-interpretable reference;
\item \emph{CBM}~\cite{koh2020concept}: a concept bottleneck on our
VLM-discovered concepts. This is a stronger CBM than usual. Human concept
annotations are missing for most benchmarks, and LLM-generated
vocabularies~\cite{oikarinen2023labelfree,yang2023language} may include
concepts that are not visible in the image~\cite{srivastava2024vlg}. Our
concepts were observed in each image and give per-image supervision. The
top-$K$ concepts per class, ranked by weighted pointwise mutual
information (PMI), $p(c \mid y)\log\frac{p(c \mid y)}{p(c)}$, with $p(\cdot)$ the concept frequencies within class $y$ and overall ($K\in\{5,10,20\}$, class
names masked), are
predicted from the frozen CLIP embedding and mapped to classes by a sparse
(L1) linear head, with $K$ and the L1 weight tuned on validation. Since
concepts and encoder are shared, this baseline isolates the effect of using
concepts as visual tokens rather than as scores;
\item \emph{OCB}~\cite{steinmann2025object}: the closest object-centric concept model, with Mask R-CNN or SAM object proposals; we report the values of the original paper on its datasets.
\end{itemize}

\begin{figure*}[t]
\centering
\includegraphics[width=\textwidth]{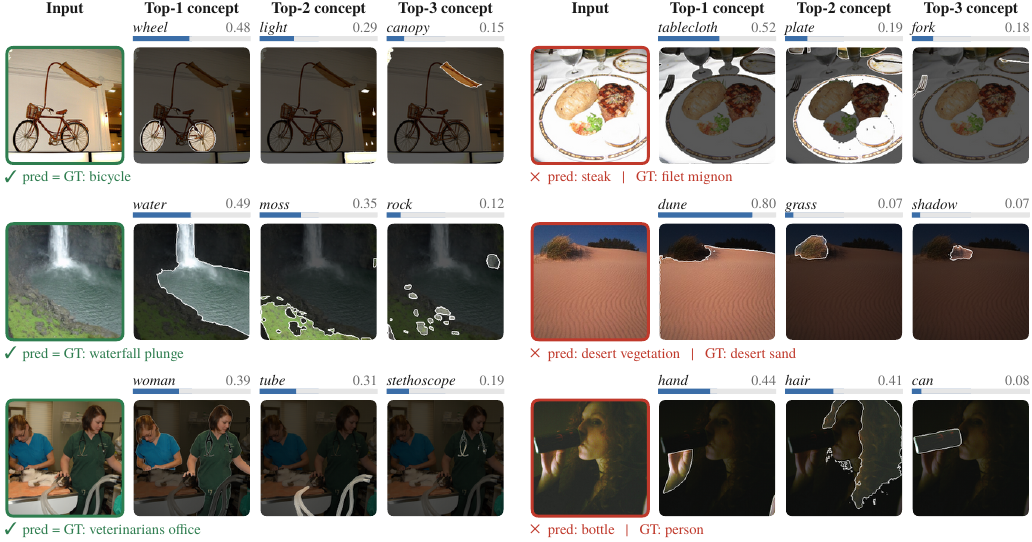}
\caption{\textbf{Qualitative CELESTE explanations.} For each image, the input and
its three most-attended concepts, each with its spotlight mask and attention
weight $a$ (bar). \textcolor[HTML]{2E7D4F}{Green}/\textcolor[HTML]{C0392B}{red}
frames mark correct/wrong predictions. Examples from Food-101, SUN397, and
PASCAL VOC.}
\label{fig:qualitative}
\end{figure*}

\noindent\textbf{Implementation details.}  We use Qwen3-VL-8B-Instruct~\cite{bai2025qwen3vltechnicalreport} as VLM, SAM3~\cite{carion2026sam} as text-promptable segmenter and CLIP ViT-L/14-336~\cite{radford2021learning} as vision encoder. All the models are kept frozoder. All these models en; concepts, masks and tokens are computed once and cached. The
classifier is trained with AdamW, peak learning rate $3\times10^{-4}$ with a one-cycle schedule (10\% warm-up), weight decay $0.05$, batch size 256, for up to 40 epochs with early stopping. The checkpoint with the best value of the headline validation metric (balanced accuracy, mAP on PASCAL VOC, per-rule balanced accuracy on COCOLogic-V2) is evaluated on the test set.

\subsection{Main results}
Table~\ref{tab:main} compares two of the three variants of CELESTE, as described in~\ref{par:celeste_variants}, against CBM and the Black-box Clip baseline. We draw four observations.

\noindent\textbf{CELESTE\ is the most accurate interpretable model.} On every dataset and metric, the best interpretable model is a CELESTE\ variant, and both variants outperform the CBM on every metric of all five benchmarks. With the background token, CELESTE\ outperforms the CBM by 5.2, 13.4, and 10.3 points in balanced accuracy on MIT, SUN397, and Food-101, by 9.7 mAP on PASCAL VOC, and by 3.3 points in balanced accuracy on COCOLogic-V2. With \textit{Spotlight} tokens only, the margin is 4.1 to 12.2 points of balanced accuracy on the single-label datasets, 8.9 mAP and 30.3 exact match on PASCAL VOC, and 2.1 balanced accuracy on COCOLogic-V2. 
Since both models share this concept pool and the encoder, CELESTE's gains stem from how concepts reach the classifier: as visual tokens it can see, rather than as scores. Moreover, the two models differ in what they explain: a CBM attributes its prediction to concept scores estimated from the entire image, whereas each concept used by CELESTE comes with its visual evidence, i.e., the region from which it was computed.

\noindent\textbf{Concept tokens alone are already competitive.}  With
spotlight tokens only, every prediction is computed exclusively from named, localized regions of the image. Still, CELESTE\ retains 99\% of the mAP of the black-box model on PASCAL VOC and over 99\% of its balanced accuracy on COCOLogic-V2, where classes are defined by the objects in the image; on COCOLogic-V2 it even exceeds the black-box model in exact match (19.2 vs.\ 18.6). On scene and food recognition, it retains 98\%, 94\% and 98\% of the balanced accuracy on MIT, SUN397 and Food-101: the gap is largest on SUN397 (4.8 points, vs.\ 2.0 on MIT and 2.1 on Food-101), whose scene categories depend most on global layout and texture, which no single concept captures.

\noindent\textbf{The background token narrows the remaining gap.} Adding the background token improves balanced accuracy by 1.1, 1.2 and 0.5 points, bringing CELESTE\ within 0.9, 3.5 and 1.6 points of the black-box model on MIT, SUN397 and Food-101. On PASCAL VOC, it improves mAP by 0.8, nearly matching the black-box model (91.5 vs.\ 91.7), although exact match decreases by 2.6 points, with high variance across seeds; on COCOLogic-V2, it surpasses the black-box model in balanced accuracy (88.0 vs.\ 87.1). Since spotlight tokens alone already close most of the gap, the background token acts as a complement for the context the concepts do not cover, rather than as a requirement.

\noindent\textbf{Why not the full image.}
OCB~\cite{steinmann2025object} restores context with the full-image embedding,
which exposes all concepts at once and lets the classifier bypass
them~\cite{havasi2022addressing,parisini2026leakage}; our background token
only carries what the concepts miss, a \emph{benign} form of
leakage~\cite{zarlenga2026defense}.
For a like-for-like comparison, we add the full image to CELESTE
(Tab.~\ref{tab:fullimage}): with OCB's inputs and metrics, CELESTE outperforms it
by 6.3 mAP on PASCAL VOC, 4.9 accuracy on SUN397 and 1.3 balanced accuracy on
COCOLogic-V2. It also outperforms OCB \emph{without} the full image
(Spotlight\,+\,Bg, Tab.~\ref{tab:main}), where adding it gains only 0.5 mAP on
VOC and 2.6 points on SUN397, and costs 0.6 on COCOLogic-V2.

\begin{figure*}[t]
\centering
\includegraphics[width=\textwidth]{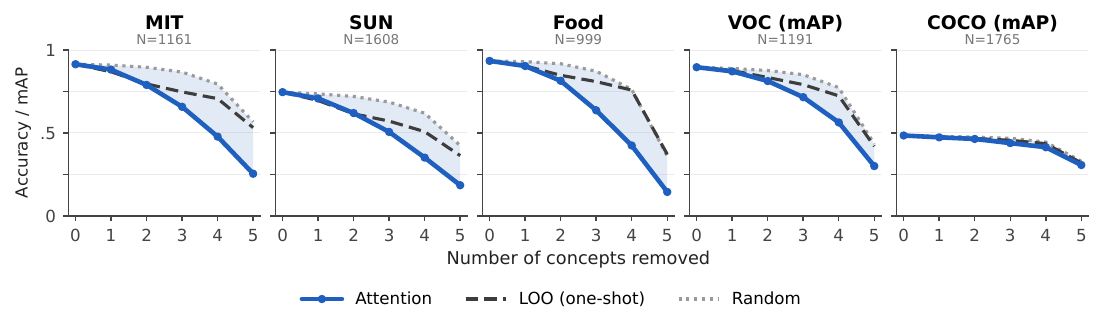}
\caption{\textbf{Effect of removing concepts.} Accuracy (MIT, SUN, Food) or mAP
(VOC, COCO) as the $k$ most important concepts are removed, ranked by attention,
one-shot LOO score, or at random (images with $\geq$5 concepts, seed 0; $N$ images
per dataset).}
\label{fig:faith}
\end{figure*}

\subsection{Ablation studies}\label{sec:abl}
\noindent\textbf{Token design.} In Tab.~\ref{tab:token_qwen} we ablate how the design of the concept token impacts the final performances. 
\emph{Mask only} token means the concept crop with everything outside the mask blacked out; \emph{Spotlight}, our token, keeps the crop but dims the background to 40\%; \emph{Spotlight$+$contour} additionally
draws a 3\,px red contour on the mask boundary, in the spirit of~\cite{shtedritski2023does}.

The \emph{Mask only} token is the worst design by a wide margin ($-$16 to $-$18 balanced accuracy on MIT, SUN397 and Food-101, $-$11.5 mAP on VOC): a hard-masked crop discards the context CLIP needs to recognize an object and is far from the images it was trained on, whereas the spotlight keeps that context while still marking which region the concept refers to. Adding a red contour does not help: it lowers accuracy on every dataset ($-$0.5 to $-$1.3 balanced accuracy on the three single-label datasets, $-$0.4 to $-$0.6 on COCOLogic-V2 and VOC, where it also costs 2.5 macro-F1 points), so the outline is a cue not exploited in our setting. The spotlight token is thus the most accurate of the one-token-per-concept designs, and it keeps a one-to-one correspondence between tokens and concepts.

\subsection{Explanations}\label{sec:expl}

\noindent\textbf{Faithfulness.}
We test whether attention reflects the concepts that drive the prediction, on test images with at least two concepts. We compare attention with leave-one-concept-out (LOO) importance, \ie, the drop in predicted-class
probability $p(\hat y)$ when a single concept token is removed, using Spearman
correlation and top-1 hit rate (how often the most-attended concept is also the
most influential). We then remove concepts according to attention and measure
the drop $\Delta p$ for the most-attended concept and the area under the deletion
curve~\cite{petsiuk2018rise}. 

Attention identifies influential concepts well above chance on all five datasets
(Tab.~\ref{tab:faith}). The most-attended concept is also the most influential
1.7--2.6$\times$ as often as chance, removing it lowers $p(\hat y)$ 2.7--4$\times$
more than removing a random concept, and deletion AUC is lower than random
everywhere. Agreement over the full ranking, however, is modest (Spearman
.09--.24), in line with the known limits of attention as
explanation~\cite{jain2019attention}: attention reliably identifies \emph{which} concepts are most significant, but less effectively determines their precise order.

\begin{table}[ht]
\centering\small
\caption{\textbf{Faithfulness of attention} (Spotlight, mean over 3 seeds).
Top-1 hit: chance in parentheses. $\Delta p$ and deletion AUC: attention\,/\,random
(AUC: lower is better).}
\label{tab:faith}
\setlength{\tabcolsep}{2.5pt}
\begin{tabular}{lccccc}
\toprule
 & MIT & SUN & Food & VOC & COCO\\
\midrule
Spearman ($\rho$)  & .18 & .24 & .12 & .09 & .09\\
Top-1 hit            & .45 (.18) & .49 (.19) & .44 (.25) & .40 (.23) & .41 (.17)\\
$\Delta p$ & .07/.02 & .11/.03 & .08/.03 & .04/.01 & .04/.01\\
Del.\ AUC  & .48/.67 & .37/.54 & .56/.70 & .76/.86 & .75/.82\\
\bottomrule
\end{tabular}
\end{table}

Fig.~\ref{fig:faith} measures faithfulness through accuracy. Removing concepts
in decreasing attention order degrades performance faster than random removal and
than one-shot LOO, which ignores how importance changes as concepts are removed.
The gap is clear on MIT, SUN397, Food-101 and VOC, but small on COCOLogic-V2,
where the curves nearly overlap. Similar results apply for $p(\hat{y})$, and we report them in supplementary material. Overall, attention identifies the concepts that drive the
prediction.


\subsection{Qualitative results: visual evidence}\label{sec:qual}
\noindent\textbf{Explanations with visual evidence.} Fig.~\ref{fig:qualitative}
shows CELESTE explanations as ranked concepts, each tied to the image region
it was computed from. A user can therefore check both \emph{what} the model
relied on and \emph{where} it is.  
Object classes rest on one part that identifies them (\emph{wheel}, $0.48$, for \emph{bicycle}). Scene classes rest on several
co-occurring elements: \emph{water}, \emph{moss} and \emph{rock} for
\emph{waterfall plunge}, or \emph{woman}, \emph{tube} and \emph{stethoscope}
for \emph{veterinarians office}. In that last case, the class is recognized
from small, specific tools rather than from the people in the scene.

\noindent\textbf{Explaining errors.} Grounded concepts also show the kind of
error behind a wrong prediction. \emph{(i) Missing discriminative evidence.}
For \emph{filet mignon} predicted as \emph{steak}, all top concepts are
table context (\emph{tablecloth}, \emph{plate}, \emph{fork}) and none
describes the meat. The model never found the cue that separates the two
fine-grained classes. \emph{(ii) Ambiguous scene.} For \emph{desert sand}
predicted as \emph{desert vegetation}, \emph{dune} dominates ($0.80$), but
\emph{grass} marks a real shrub in the image. The error comes from label
ambiguity, not from a perception failure. \emph{(iii) Multiple objects.} For
\emph{person} predicted as \emph{bottle}, the strongest concepts
(\emph{hand}, \emph{hair}) support the ground truth, and the held object is
grounded only weakly as \emph{can} ($0.08$). In this case, the explanation
points to the correct class even though the prediction does not.


\subsection{User study}\label{sec:user}
To assess whether CELESTE explanations are meaningful to humans, we conduct
an anonymous online user study with 18 participants (13 working in ML) on 19
correctly classified test images, each one with 3--6 concepts. 
Concepts are shown as the model receives them, as \textit{spotlight} tokens. The study has three tasks.

\noindent\textbf{Q1 (simulatability):} 
From the unnamed crops alone, participants pick the
predicted class among four options: the prediction, the model's second and third
most probable classes, and a random class.
If the concepts convey the reasoning of the model, participants should recover its prediction, and their mistakes should fall on
the classes the model itself finds close.

\noindent\textbf{Q2 (plausibility):} 
Given the prediction and the named concepts, participants rate on a 1--5 scale how plausible and useful the concepts are for the predicted class.

\noindent\textbf{Q3 (attention ranking):} 
For each predicted class, participants choose
between the two concept sets most often top-attended and the two most often
bottom-attended across its correct test images (We report details in the supplementary).

\begin{table}[t]
\centering\small
\caption{\textbf{User study} (18 participants, 342 answers). Q1: accuracy in recovering the
predicted class from the concepts (4 options). Q2: plausibility, rating between 1--5. Q3: binary choice between the top-attended concept set and the bottom-attended one. 
Brackets: 95\% cluster bootstrap over participants.}
\label{tab:user}
\setlength{\tabcolsep}{4pt}
\begin{tabular}{lccc}
\toprule
 & Q1 (chance 25\%) & Q2 (1--5) & Q3 (chance 50\%)\\
\midrule
Food-101   & 69\% [61, 77]  & 3.62 & 91\% [82, 98]\\
MIT        & 85\% [76, 92]  & 3.85 & 99\% [96, 100]\\
SUN397     & 66\% [57, 73]  & 3.27 & 69\% [60, 77]\\
PASCAL VOC & 100\%          & 3.57 & 77\% [67, 87]\\
\midrule
All        & 80\% [75, 84]  & 3.56 & 83\% [78, 88]\\
\bottomrule
\end{tabular}
\end{table}

\noindent\textbf{Results.} Participants recovered the prediction from the concepts
alone in 80\% of cases (chance 25\%, Tab.~\ref{tab:user}), and 60 of the 70 errors
fell on the model's second or third class, suggesting that participants tend to confuse the same classes as the model.
Participants also rated the concepts as plausible and useful (Q2; mean 3.56, median 4, 55\% of ratings ${\geq}4$).
Ratings were higher when participants correctly identified the predicted class  (3.69 vs.\ 3.06, Mann--Whitney $p{<}10^{-4}$), suggesting an association between perceived explanation quality and understanding of the prediction. 
For Q3, participants preferred the most-attended concepts in 83\% of paired comparisons (chance 50\%), indicating that the attention ranking is consistent with human judgment.
Inter-participant agreement is fair (Fleiss' $\kappa=0.35$ for Q1 and $0.38$ for Q3).
Although based on 19 images and 18 participants, mostly working in machine learning, the study shows that CELESTE's concepts are sufficient for users to recover the model's decision, reflect its actual confusion, and rank them in an order that matches human judgment.

\section{Conclusion}
We presented CELESTE, a concept-based classifier in which each concept is
discovered by a VLM, grounded by a text-promptable segmenter, and seen by the
classifier as a spotlight token, with no concept annotations, predefined
vocabulary, or fine-tuning. CELESTE outperforms a CBM built on the same concepts
on all five benchmarks and approaches a black-box CLIP classifier, with a
background token recovering context without full-image leakage. Its explanations
are grounded in visual evidence, faithful above chance, and understandable to
users.

\noindent\textbf{Limitations.}
CELESTE inherits the errors of its frozen models: the VLM may name absent
concepts, and the segmenter may fail on abstract words (\eg, ``atmosphere'').
Single-layer attention is an imperfect explanation signal, which we complement
with faithfulness and user analyses. Inference requires one VLM call per image
and one segmenter call per concept.
 

\bibliographystyle{ieeenat_fullname}
\bibliography{main}


\end{document}